\pdfoutput=1
\documentclass[10pt,twocolumn,letterpaper]{article}
\usepackage[letterpaper,textwidth=6.875in,textheight=8.875in,top=0.95in]{geometry}
\usepackage{times,microtype}
\usepackage{graphicx,amsmath,amssymb,booktabs,tabularx,multirow,xspace,etoolbox}
\usepackage[table]{xcolor}
\usepackage[font=small,labelsep=period]{caption}
\usepackage[numbers,sort&compress]{natbib}
\usepackage[hyphens]{url}
\definecolor{linkBlue}{HTML}{365E80}
\usepackage[breaklinks,colorlinks,allcolors=linkBlue]{hyperref}
\usepackage[capitalize]{cleveref}

\definecolor{tbBlue}{HTML}{4A607A}
\definecolor{tbTeal}{HTML}{1B7A6E}
\makeatletter
\newcommand{\trackbackrow}{\noalign{%
  \begingroup\color{teal!8}%
  \hrule height\ht\@arstrutbox depth\dp\@arstrutbox
  \kern-\dimexpr\ht\@arstrutbox+\dp\@arstrutbox\relax
  \endgroup}}
\makeatother
\newcommand{\methodname}{TrackBack}
\newcommand{\titlemethod}{{\LARGE\bfseries\textcolor{tbBlue}{Track}\textcolor{tbTeal}{Back}}}

\newcommand{\papertitle}[1]{\titlemethod: Improving Humanoid Motion Executability via Closed-Loop Execution Feedback}
\title{\parbox{0.85\textwidth}{\centering\Large\bfseries\papertitle{\space}}}
\author{Tianyu Xiong\textsuperscript{1,*} \quad
Yi Lu\textsuperscript{1,*} \quad
Qingrui Zhao\textsuperscript{1} \quad
Xiao-Xiao Long\textsuperscript{2} \quad
Qiu Shen\textsuperscript{1,\dag} \quad
Xun Cao\textsuperscript{1}\\[4pt]
\small\textsuperscript{1}School of Electronic Science and Engineering, Nanjing University, Nanjing, China\\
\small\textsuperscript{2}School of Intelligence Science and Technology, Nanjing University, Suzhou, China}

\date{}
\hypersetup{
  pdftitle={TrackBack: Improving Humanoid Motion Executability via Closed-Loop Execution Feedback},
  pdfauthor={Tianyu Xiong, Qiu Shen, Xun Cao}
}
\makeatletter
\appto\@maketitle{%
  \begin{minipage}{\textwidth}
    \centering
    \captionsetup{hypcap=false}
    \includegraphics[width=\linewidth]{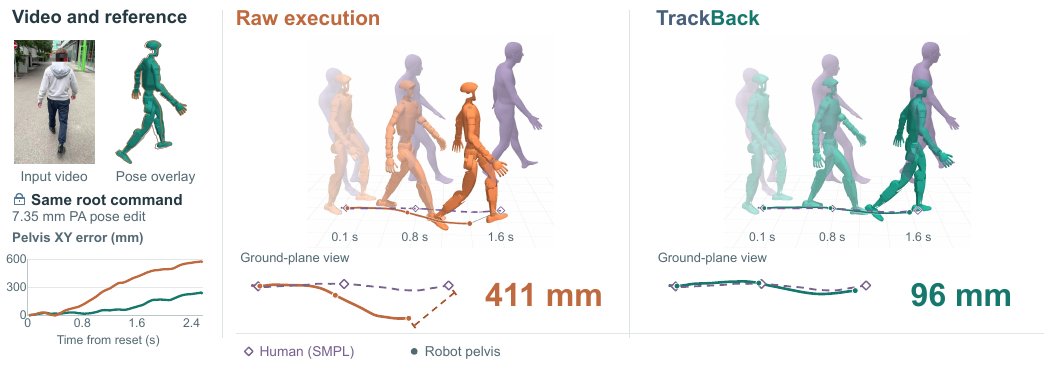}
    \captionof{figure}{\textbf{Small joint edits steer the executed path.} On an outdoor EMDB walk, Raw (orange) and TrackBack (green) share the exact same root command and differ by only 7.35 mm in Procrustes-aligned reference pose. Ground-plane traces compare each executed pelvis trajectory against the human ground truth (dashed purple). Across three progressive snapshots, TrackBack keeps the simulated robot closely aligned with the person, cutting horizontal pelvis error from 411 to 96 mm at the third snapshot.}
    \label{fig:motivation}
  \end{minipage}\par\medskip}
\makeatother
\begin{document}
\setlength{\dbltextfloatsep}{10pt plus 2pt minus 2pt}
\setlength{\textfloatsep}{10pt plus 2pt minus 2pt}
\setlength{\dblfloatsep}{7pt plus 1pt minus 1pt}
\maketitle
\begin{abstract}
Recovering physically executable humanoid motions from monocular video offers a scalable path toward robot skill acquisition. However, because reference estimation is decoupled from closed-loop control, even kinematically accurate video estimates frequently drift or lose balance during execution. We introduce \textbf{TrackBack}, a lightweight refinement module that improves the physical executability of humanoid reference motions by backpropagating closed-loop tracking dynamics through a differentiable world model. By locking the estimated root trajectory and refining only joint commands in a single forward pass, TrackBack reveals a striking physical mechanism: subtle reference joint edits alone can substantially improve executed root tracking and global path accuracy. Across real-world video benchmarks, non-RGB robot motions, and zero-shot transfer to an unseen controller, TrackBack achieves excellent performance at minimal pose cost and millisecond refinement latency. Together, these results demonstrate a practical, portable bridge from monocular video to physics-ready humanoid execution. Project page is available at
\href{https://bear-ty.github.io/Trackback_web/}
{\textbf{\textcolor{blue}{TrackBack}}}.
\end{abstract}

\section{Introduction}\label{sec:introduction}
Translating monocular human videos into physically executable humanoid motions offers a scalable foundation for embodied imitation and robot skill acquisition. Recent progress has advanced both ends of this pipeline: world-grounded human motion recovery reconstructs accurate 3D poses and global trajectories from in-the-wild video~\cite{shen2024gvhmr,shin2024wham,wang2024tram}, direct video-to-robot estimators map visual observations straight into embodiment-specific joint commands~\cite{xiong2026beyondretarget}, and reinforcement learning controllers enable humanoids to track diverse whole-body skills~\cite{luo2023phc,luo2026sonic}. Yet a persistent gap remains when visual estimation meets closed-loop physics: once an estimated reference is executed by a tracking controller, the humanoid frequently drifts off the demonstrated path, turns off-heading, or loses balance.

This failure stems from a structural decoupling between reference estimation and physical execution. A video estimator predicts where the robot's joints should be kinematically, whereas the physical robot executing those commands must simultaneously bear weight, exchange impulsive contact forces with the ground, and regulate whole-body momentum. Because each reference command alters the controller's action and shifts the physical state seen at subsequent steps, purely kinematic supervision is blind to how subtle articulation errors compound through feedback control and ground contact. Conversely, modifying a reference solely to make it easier to track invites a degenerate shortcut---shrinking strides or damping movement improves tracking scores while pulling the executed robot farther from the person in the video.

To bridge this gap, we introduce \textbf{TrackBack}, a lightweight, plug-in refinement module that improves humanoid motion executability directly from the closed-loop physical consequences of reference commands. During training, we attach a frozen whole-body tracking policy and a frozen differentiable world model downstream of the explicit reference interface~\cite{liao2026supermimic,xiong2026beyondretarget}. Unrolling the closed-loop state-action dynamics over a local physical horizon allows execution gradients to train a temporal residual adapter---either standalone for black-box and non-RGB references, or jointly with a pretrained video estimator's joint decoder. Crucially, both the commanded reference and its predicted physical execution are supervised against the same morphology-aligned human ground truth, preventing motion damping while driving execution accuracy. At inference, the world model is discarded entirely, exporting an explicit, standard motion reference in a single forward pass. Beyond amortized learning, the same differentiable execution loop also supports a training-free test-time optimization (\textbf{TTO}) counterpart, enabling a direct study of online refinement versus single-pass generation.

A key design choice in TrackBack is to keep the estimator's predicted root trajectory strictly identical frame-for-frame and restrict learning exclusively to bounded joint edits. Rather than merely serving as a stability constraint, this root-locked formulation uncovers a striking physical mechanism (Fig.~\ref{fig:motivation}): even without altering the root command by a single millimeter, subtle, dynamics-aware joint refinements reshape ground contact and whole-body momentum to pull the executed root trajectory dramatically closer to both the commanded path and the person in the video.

Extensive evaluations in rigid-body MuJoCo simulation show that TrackBack substantially improves real-video execution over identically trained geometry-only baselines and two-stage retargeting, preserving its gains on strictly level ground and continuous multi-second rollouts while generalizing without fine-tuning to unseen real-world video benchmarks and non-RGB robot motions. Because TrackBack outputs standard joint-and-root motion files, its learned refinements transfer zero-shot to an entirely different control stack (SONIC~\cite{luo2026sonic}) without policy retraining, while achieving over twice the error reduction of TTO at orders-of-magnitude lower latency. Together, these results show that backpropagating closed-loop execution into visual reference estimation provides a practical, portable step toward physics-ready humanoid motion acquisition from monocular video.

In summary, our main contributions are:
\begin{itemize}
  \item \textbf{Closed-loop execution-aware reference learning.} We introduce a lightweight refinement module trained by backpropagating closed-loop tracking and world-model dynamics through a frozen tracker, operating either standalone on explicit humanoid references or jointly with an upstream video decoder in a single forward pass.
  \item \textbf{Root-locked joint steering discovery.} We demonstrate that holding the root trajectory strictly fixed while applying subtle, bounded joint edits alone markedly improves executed root tracking and global path accuracy via coordinated whole-body dynamics.
  \item \textbf{Amortized learning vs.\ test-time optimization and broad transfer.} We systematically contrast single-pass amortized generation against training-free test-time optimization (TTO) through the same execution loop, and validate consistent gains across unseen real videos, non-RGB robot motions, and an unseen tracking controller.
\end{itemize}

\section{Related Work}\label{sec:related}
Generating physically executable humanoid motions from monocular video lies at the intersection of visual motion reconstruction, physical humanoid control, and differentiable dynamics. Below, we review related literature along these three threads and highlight how TrackBack bridges the gap between them.

\noindent\textbf{From monocular video to humanoid motion references.}
Reconstructing 3D human motion from monocular video builds largely on parametric body models such as SMPL~\cite{loper2015smpl}. Early image-based estimators regress pose and shape directly from single frames~\cite{kanazawa2018hmr}, with recent advances incorporating tokenized pose priors~\cite{dwivedi2024tokenhmr} and promptable conditioning~\cite{wang2025prompthmr}. To enforce motion coherence across frames, video-based methods introduce temporal encoding and learned kinematic priors~\cite{choi2021tcmr,kocabas2020vibe,rempe2021humor}. Because camera movement entangles global human displacement with ego-motion, recent world-grounded approaches explicitly recover trajectories in a fixed world frame through generative global infilling~\cite{sun2023trace,yuan2022glamr}, joint camera--human optimization~\cite{kocabas2024pace,ye2023slahmr}, or contact- and gravity-aware estimation~\cite{shen2024gvhmr,shin2024wham,wang2024tram}, benchmarked on grounded real-world datasets such as EMDB and RICH~\cite{huang2022rich,kaufmann2023emdb}.

Translating these human motions onto humanoid embodiments traditionally relies on kinematic motion retargeting, ranging from constrained inverse kinematics and feasibility time-warping~\cite{ayusawa2017retarget,gleicher1998retarget,zheng2015timewarp} to learned skeleton mapping~\cite{villegas2018nkn} and general-purpose optimization frameworks such as GMR~\cite{araujo2025gmr}. More recently, direct video-to-robot estimators bypass intermediate human meshes to decode robot joint sequences directly from visual evidence~\cite{xiong2026beyondretarget}. While these approaches produce increasingly accurate kinematic references, they remain decoupled from the downstream closed-loop physics that govern real robot execution.

\noindent\textbf{Physics-aware estimation and humanoid whole-body control.}
Enforcing physical plausibility during monocular pose recovery helps suppress depth ambiguity, foot sliding, and ground penetration. One line of work refines kinematic estimates via contact-constrained trajectory optimization or learned dynamics priors~\cite{shimada2020physcap,shimada2021neuralphyscap,xie2021phys,zhang2024physpt}, while simulation-in-the-loop approaches couple visual perception directly with a simulated character controller so that physical states guide subsequent pose predictions~\cite{luo2022embodiedpose,yuan2021simpoe}. However, these methods refine the motion of a \emph{virtual human} matching the observed body. A humanoid robot differs substantially in link lengths, inertia, and joint limits, so an externally trained, frozen robot tracker responds very differently to the same apparent foot placement.

On the control side, reinforcement learning has enabled simulated avatars and physical humanoids to track diverse whole-body motions, progressing from skill imitation and universal character trackers~\cite{luo2023phc,peng2018deepmimic,tessler2024maskedmimic} to expressive and agile real-world humanoid policies~\cite{cheng2024exbody,fu2024humanplus,he2024omnih2o,he2024h2o,he2025asap,ji2026exbody2,luo2026sonic}. Yet controller training and evaluation typically assume a clean, fixed reference motion. When driven by noisy video predictions, naively optimizing a reference for ease of tracking can shrink strides away from the observed person; conversely, refining a standard explicit joint-and-root reference preserves portability across distinct controllers without retraining the policy.

\noindent\textbf{Differentiable dynamics and short-horizon control.}
Differentiable physics engines such as Brax and MJX provide analytic gradients through rigid-body simulation~\cite{freeman2021brax,mujoco2026mjx}, though long-horizon contact discontinuities frequently induce noisy or exploding gradients~\cite{suh2022gradient}. Short-horizon differentiable rollouts address this bottleneck by restricting backpropagation to local physical windows---bootstrapping beyond the horizon with a critic~\cite{xu2022shac}, differentiating physical imitation rollouts~\cite{ren2023diffmimic}, or scaling humanoid control through a learned differentiable world model~\cite{liao2026supermimic}. Whereas these methods differentiate through dynamics to optimize the \emph{tracking policy}, we invert the paradigm: we freeze both the policy and the world model and backpropagate closed-loop execution gradients \emph{upstream} into the reference motion, supporting both direct test-time refinement and amortized single-pass generation.

Overall, prior pipelines either optimize visual references without closed-loop robot dynamics or optimize tracking policies while treating noisy video references as fixed inputs. TrackBack closes this loop by turning a frozen tracker and world model into a differentiable execution prior that directly teaches a video estimator---and its lightweight residual interface---how to produce physically faithful humanoid references.

\section{Method}\label{sec:method}
\begin{figure*}[t]
    \centering
    \includegraphics[width=\textwidth]{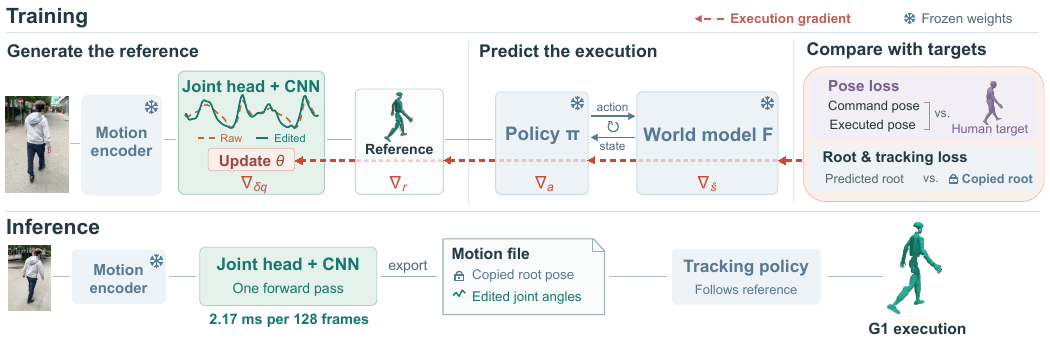}
    \caption{\textbf{Overview of TrackBack.} During training (top), the joint head and temporal CNN refine joint commands while copying the root trajectory. A frozen tracking policy and differentiable world model exchange actions and states to predict execution; pose and root losses against the human target and copied root propagate execution gradients (dashed red) back to the generator. At inference (bottom), the world model is discarded and a single forward pass refines a 128-frame clip in 2.17 ms, exporting a standard motion file for the tracking policy.}
    \label{fig:method}
\end{figure*}

Given a monocular video, our goal is to generate an explicit humanoid reference motion whose \emph{actual} closed-loop execution closely reproduces the demonstrated person in world coordinates (Fig.~\ref{fig:method}). Our core insight is to attach a frozen tracking policy and a frozen differentiable world model downstream of the reference interface, turning future execution consequences into analytic gradients with respect to joint commands.

\subsection{Morphology Alignment}
\label{sec:formulation}
Let $x$ denote the visual observations consumed by a pretrained video-to-humanoid estimator $E_{\psi_0}$, which outputs an initial robot reference $r^{0} = E_{\psi_0}(x) = \{(q_t^0, p_t^0, R_t^0)\}_{t=0}^{T-1}$ comprising the 29 joint angles $q_t^0$ of the Unitree G1 humanoid, root position $p_t^0$, and root orientation $R_t^0 \in SO(3)$. Rather than re-regressing global trajectories, we learn parameters $\theta$ that refine \emph{only} the joint commands:
\begin{equation}
  r^{\theta}(x) = \{(q_t^0 + \delta q_t^{\theta},\, p_t^0,\, R_t^0)\}_{t=0}^{T-1},
  \label{eq:param}
\end{equation}
while holding the root path $(p_t^0, R_t^0)$, body scale, and initial joint pose strictly identical to $r^0$. This root-locked design serves two purposes. Practically, jointly optimizing root trajectories can destabilize closed-loop tracking and trigger premature height-limit failures, whereas locking the root preserves rollout stability (Supp.\ Sec.~\ref{sec:supp_training}). Scientifically, copying the root path frame-for-frame guarantees that any improvement in the robot's simulated world trajectory must arise solely from how edited joint commands reshape ground contact and feedback control.

Because human demonstrators and humanoid robots have different limb proportions, scoring execution directly against raw human joint positions conflates tracking error with anatomical mismatch. Let $Y_{t,k}^{\mathrm{hum}}$ denote human landmark $k$ at time $t$. We construct a fixed, robot-proportioned human target $Y = \mathcal{M}(Y^{\mathrm{hum}})$ recursively along the semantic skeleton: for each non-root landmark $k$ with parent $i$ and fixed segment scale $\kappa_k$,
\begin{equation}
  Y_{t,k} = Y_{t,i} + \kappa_k\bigl(Y_{t,k}^{\mathrm{hum}} - Y_{t,i}^{\mathrm{hum}}\bigr).
  \label{eq:morph}
\end{equation}
This recursive scaling preserves observed limb directions under humanoid proportions (Supp.\ Sec.~\ref{sec:supp_metrics}), providing a single immutable ground-truth target $Y$ for scoring both the commanded reference and its executed rollout.

\subsection{Differentiable Closed-Loop Rollout}
\label{sec:rollout}
A kinematic loss applied only to the reference trajectory ignores how small joint adjustments compound under feedback control and contact dynamics. To expose these physical consequences as gradients, we unroll a frozen RL tracking policy $\pi_{\phi}$ together with a frozen learned world model $F_{\omega}$ over a local horizon:
\begin{equation}
\begin{aligned}
  a_t &= \pi_{\phi}\bigl(h_t,\, G(r^{\theta}, t)\bigr), \\
  \hat{s}_{t+1} &= F_{\omega}(\hat{s}_t,\, a_t,\, \xi), \\
  h_{t+1} &= U\bigl(h_t,\, O(\hat{s}_{t+1}, a_t)\bigr),
\end{aligned}
\label{eq:rollout}
\end{equation}
where $\hat{s}_t$ is the predicted robot state (root pose, joint angles, and linear/angular velocities), $h_t$ is the proprioceptive observation history, and $\xi$ is the fixed nominal dynamics context. Here $G$ extracts a short preview of future reference commands, $O$ maps predicted states and actions into proprioceptive observations, and $U$ advances the observation history. Because every predicted state feeds back into the next policy query, an early joint edit---for example, subtly shifting an ankle angle at foot contact---alters ground-reaction impulses, body velocity, and subsequent policy corrections across the entire window.

During training, we unroll two windows at the head and tail of each clip, each initialized independently from the original reference states (Supp.\ Sec.~\ref{sec:supp_training}). Each window spans $H=64$ control steps---long enough to capture multi-step gait and contact feedback while remaining within the reliable predictive regime of the world model. Both windows contribute to a single optimizer update, while the rigid-body simulator (MuJoCo) is used solely for evaluation.

\subsection{Amortized Single-Pass Reference Learning}
\label{sec:learning}
\noindent\textbf{Dual-fidelity execution objective.}
Optimizing purely for low tracking error creates a subtle shortcut: shrinking strides or damping articulation makes a reference easier to follow while pulling the executed robot farther from the person in the video. We prevent this failure mode by supervising both the commanded root-local semantic points $X^{\theta}$ and the predicted executed points $\hat{X}$ against the \emph{same} morphology-aligned human target $Y$:
\begin{equation}
\begin{aligned}
  \mathcal{L}_{\mathrm{total}} &= \lambda_{\mathrm{ref}}\,\ell_{\mathrm{sem}}(X^{\theta}, Y) + \lambda_{\mathrm{exec}}\,\ell_{\mathrm{sem}}(\hat{X}, Y) \\
  &\quad + \mathcal{L}_{\mathrm{track}}(\hat{s}, r^0) + \mathcal{L}_{\mathrm{root}}(\hat{s}, r^0) + \mathcal{L}_{\mathrm{reg}}.
\end{aligned}
\label{eq:loss}
\end{equation}
Here $\ell_{\mathrm{sem}}$ is a normalized semantic loss combining position, local orientation, velocity, and acceleration discrepancy. The first term anchors commanded poses to the human demonstration, while the second penalizes execution drift away from that same demonstration. $\mathcal{L}_{\mathrm{track}}$ maximizes the frozen tracker's reward and minimizes predicted early-termination probability against the fixed original reference $r^0$. Crucially, $\mathcal{L}_{\mathrm{root}}$ explicitly penalizes predicted root XY, height, heading, and velocity errors against the unchanged root trajectory in $r^0$---directly instructing the joint generator how to realize the supplied world path. Finally, $\mathcal{L}_{\mathrm{reg}}$ regularizes edit magnitude, acceleration smoothness, and joint-limit margins, and terminated windows receive full-budget terminal penalties (Supp.\ Table~\ref{tab:loss_weights}).

Collecting the three rollout-dependent terms into $\mathcal{L}_{\mathrm{exec}} = \lambda_{\mathrm{exec}}\ell_{\mathrm{sem}}(\hat{X}, Y) + \mathcal{L}_{\mathrm{track}}(\hat{s}, r^0) + \mathcal{L}_{\mathrm{root}}(\hat{s}, r^0)$, freezing $\phi$ and $\omega$ preserves input derivatives so that execution gradients propagate through every intervening action, state, and history step back into the generator:
\begin{equation}
  \nabla_{\theta}\mathcal{L}_{\mathrm{exec}} = \left(\frac{\partial r^{\theta}}{\partial \theta}\right)^{\!\top} \nabla_{r^{\theta}}\mathcal{L}_{\mathrm{exec}}.
  \label{eq:grad}
\end{equation}

\noindent\textbf{Identity-initialized bounded generator and interfaces.}
Our pretrained base estimator pairs a frozen visual backbone and human-motion encoder with a robot joint-output head, while separate frozen branches predict camera, root, and contact cues. In our primary model, \textbf{\methodname}, we jointly train the estimator's joint-output head together with a lightweight, zero-initialized temporal CNN $C_{\theta}$ (architecture and timing in Supp.\ Sec.~\ref{sec:supp_training}). Let $\Delta q^{\mathrm{head}}$ denote the change in joint-head predictions resampled to the control clock, and let $b = 10^{\circ}$ be the per-joint edit bound. The combined dimensionless logits $z$ and bounded joint edits $\delta q^{\theta}$ are computed as
\begin{equation}
  z = \Delta q^{\mathrm{head}} / b + C_{\theta}\bigl(q^0 + \Delta q^{\mathrm{head}},\, c\bigr), \quad \delta q^{\theta} = B(q^0, z),
  \label{eq:gen}
\end{equation}
where $c$ supplies canonicalized root motion and initial-frame context, and $B(\cdot)$ continuously maps $\tanh(z)$ onto each joint's available angular margin within $[-b, b]$ without increasing existing joint-limit violations (Supp.\ Eq.~\ref{eq:safe}). At initialization, $\Delta q^{\mathrm{head}} = 0$ and $z = 0$, guaranteeing that training starts from the exact original reference $r^0$; the initial joint pose is held fixed.

This modular formulation naturally exposes an \emph{interface spectrum} trained under the exact same objective: \textbf{Head-Only} removes $C_{\theta}$ to test zero-overhead adaptation of the estimator's native decoder; \textbf{Residual-Only} freezes the entire video estimator ($\Delta q^{\mathrm{head}} \equiv 0$) to yield a plug-and-play temporal CNN adapter compatible with black-box estimators or non-RGB robot motions; and \textbf{\methodname} unites both components.

\subsection{Test-Time Optimization vs.\ Single-Pass Deployment}
\label{sec:opt_deploy}
Equation~(\ref{eq:rollout}) supplies execution gradients for both direct refinement and amortized generation. At deployment, \textbf{\methodname} discards the world model and exports a standard joint-and-root motion file in a single forward pass, requiring only $2.17$~ms of refinement overhead per clip.

\textbf{Test-Time Optimization (TTO)} instead refines each input reference directly through the same frozen policy and world model, without training a generator. Starting from the original command $r^0$, TTO optimizes a bounded temporal joint residual $\zeta$ to reduce predicted tracking error. Without test-time human ground truth, it uses pose-preservation and smoothness priors, then selects the lowest-loss iterate that passes the edit-fidelity gates (Supp.\ Sec.~\ref{sec:supp_optimization}).

\section{Experiments}\label{sec:experiments}
\subsection{Experimental Setup}
\noindent\textbf{Datasets.} All trainable refinement modules are trained strictly on AMASS, BEDLAM, and Human3.6M~\cite{mahmood2019amass,black2023bedlam,ionescu2014human36m}. \textbf{EMDB}~\cite{kaufmann2023emdb} serves as our primary in-the-wild benchmark under detected keypoints and estimated camera motion, evaluated over non-overlapping windows of up to 128 control frames (50~Hz); we report both the full benchmark and a strictly flat \textbf{Level Ground} subset. On the official \textbf{RICH} test split~\cite{huang2022rich} (50 recordings, 191 calibrated views), applying the same EMDB windowing protocol yields 984 non-overlapping blocks. We further test non-RGB transfer on official 65-frame windows from GMR-retargeted \textbf{LaFAN1} Subject~5 motions~\cite{harvey2020lafan1}. Additional indoor flat-ground evaluations on \textbf{MotionPRO}~\cite{ren2025motionpro} and continuous multi-second replays without resets are detailed in Supp.\ Secs.~\ref{sec:supp_cohorts}--\ref{sec:lafan_transfer}.

\noindent\textbf{Evaluation metrics.} All executions are evaluated in rigid-body MuJoCo simulation. On video, global mean per-joint position error (\textbf{G-MPJPE}, $\downarrow$) averages world-frame distances between 18 executed landmarks and the morphology-aligned human target after a single reset registration shared across methods. Following world-grounded motion evaluation~\cite{shen2024gvhmr}, windowed world-frame error ($\textbf{W-MPJPE}_{100}$, $\downarrow$) aligns root translation and yaw at the start of each 100-step window. Using the pelvis as root, \textbf{Root-Cmd} ($\downarrow$) and \textbf{Root-GT} ($\downarrow$) measure horizontal root error to the locked command and the registered human, respectively. We also report Procrustes-aligned reference pose error (\textbf{PA-Ref}, $\downarrow$), its shift relative to Raw ($\Delta$\textbf{PA-Ref}), and full-window completions (\textbf{Succ.}, $\uparrow$). On LaFAN1, global mean per-body position error (\textbf{G-MPBPE}, $\downarrow$) compares 14 executed rigid bodies against the fixed G1 command (additional continuous-horizon metrics in Supp.\ Sec.~\ref{sec:supp_metrics}). Unless noted otherwise, spatial errors are in mm, joint edits in degrees, and refinement latency in ms.

\begin{table*}[t]
\centering\footnotesize
\setlength{\tabcolsep}{3.5pt}
\renewcommand{\arraystretch}{1.15}
\newcommand{\scoreheader}[1]{{\scriptsize #1}}
\caption{\textbf{Closed-loop execution on real-world video in MuJoCo.} Spatial errors are in mm; $\Delta$PA-Ref denotes reference pose change relative to Raw, and Succ.\ counts full-window completions. Bold highlights the best execution accuracy and completion rate.}
\label{tab:real_triplet}
\resizebox{\linewidth}{!}{%
\begin{tabular}{@{}l*{4}{r}@{\hspace{13pt}}*{4}{r}@{\hspace{13pt}}*{4}{r}@{}}
\toprule
 & \multicolumn{4}{c}{\textbf{EMDB (All)}} & \multicolumn{4}{c}{\textbf{EMDB (Level Ground)}} & \multicolumn{4}{c}{\textbf{RICH (Official Test)}}\\
\cmidrule(lr){2-5}\cmidrule(lr){6-9}\cmidrule(l){10-13}
Method & \scoreheader{G-MPJPE$\,\downarrow$} & \scoreheader{W-MPJPE$_{100}\!\downarrow$} & \scoreheader{$\Delta$PA-Ref} & \scoreheader{Succ.$\,\uparrow$} & \scoreheader{G-MPJPE$\,\downarrow$} & \scoreheader{W-MPJPE$_{100}\!\downarrow$} & \scoreheader{$\Delta$PA-Ref} & \scoreheader{Succ.$\,\uparrow$} & \scoreheader{G-MPJPE$\,\downarrow$} & \scoreheader{W-MPJPE$_{100}\!\downarrow$} & \scoreheader{$\Delta$PA-Ref} & \scoreheader{Succ.$\,\uparrow$}\\
\midrule
Raw & 345.12 & 293.38 & --- & 496 & 292.88 & 243.89 & --- & \textbf{199} & 247.20 & 228.69 & --- & 813\\
Geometry-Only & 344.40 & 292.83 & $-0.16$ & 492 & 292.80 & 244.10 & $-0.15$ & 198 & 247.21 & 229.08 & $-0.49$ & 820\\
\trackbackrow
\textbf{TrackBack} & \textbf{316.85} & \textbf{268.46} & $+0.68$ & \textbf{500} & \textbf{265.50} & \textbf{220.79} & $+0.71$ & \textbf{199} & \textbf{236.21} & \textbf{217.85} & $-0.10$ & \textbf{828}\\
\bottomrule
\end{tabular}}
\par\smallskip\resizebox{\linewidth}{!}{\parbox{1.075\linewidth}{\raggedright\footnotesize
Evaluated over 539/39 (EMDB All), 204/15 (Level Ground), and 984/50 (RICH, 191 views) blocks/recordings; Succ.\ denominators are 541, 205, and 984.\\
Paired G-MPJPE reductions for TrackBack vs.\ Geometry-Only (95\% CI): $-27.54$ $[-34.34, -20.23]$, $-27.29$ $[-42.76, -9.56]$, and $-11.00$ $[-18.89, -3.76]$~mm.}}
\end{table*}

\begin{figure*}[!t]
\centering\includegraphics[width=.94\linewidth]{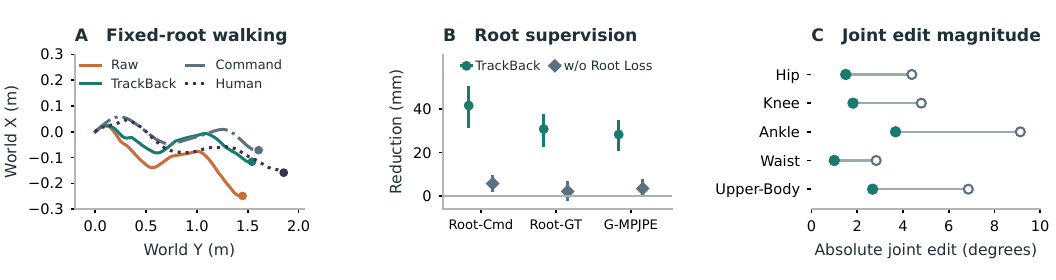}
\caption{\textbf{Steering with the joints.} A: on a level-ground walk, joint edits alone pull the executed pelvis back toward the locked command and human path. B: error reductions over Raw in Root-Cmd, Root-GT, and G-MPJPE with and without explicit root supervision (95\% CIs; Table~\ref{tab:emdb_mechanism}). C: mean (filled) and 95th-percentile (open) absolute joint edits by body group on EMDB.}
\label{fig:mechanism}
\end{figure*}
\begin{table*}[t]
\centering\small
\setlength{\tabcolsep}{6pt}
\renewcommand{\arraystretch}{1.12}
\caption{\textbf{Comparisons, ablations, and zero-shot controller transfer on EMDB.} Spatial errors are in mm, Time is per-clip refinement latency in ms (128 frames, RTX 3090), and Succ.\ counts completions out of 541 blocks. Each $\Delta$ vs.\ Raw is computed on paired valid frames with Raw (Supp.\ Sec.~\ref{sec:supp_external}).}
\label{tab:emdb_mechanism}
\begin{tabularx}{\linewidth}{@{}Xrrr@{\hspace{15pt}}rrrr@{}}
\toprule
\multirow{2}{*}{Method} & \multirow{2}{*}{G-MPJPE $\downarrow$} & \multicolumn{4}{c}{$\Delta$ vs.\ Raw $\downarrow$} & \multirow{2}{*}{Succ. $\uparrow$} & \multirow{2}{*}{Time $\downarrow$}\\
\cmidrule(lr){3-6}
 & & G-MPJPE & Root-Cmd & Root-GT & PA-Ref & & \\
\midrule
\rowcolor{gray!10}\multicolumn{8}{l}{\textbf{A. Baselines \& Test-Time Optimization}}\\
Raw & 345.12 & --- & --- & --- & --- & 496 & 0\\
\mbox{GMR~\cite{araujo2025gmr}} & 365.14 & $+30.56$ & --- & $+35.96$ & $+19.50$ & 494 & ---\\
TTO & 336.90 & $-13.08$ & $-19.23$ & $-13.48$ & $+0.19$ & \textbf{504} & 41,400\\
\trackbackrow
\textbf{\methodname} & \textbf{316.85} & $\mathbf{-28.27}$ & $\mathbf{-41.56}$ & $\mathbf{-30.76}$ & $+0.68$ & 500 & \textbf{2.17}\\
\addlinespace[2pt]
\rowcolor{gray!10}\multicolumn{8}{l}{\textbf{B. Supervision \& Interface Ablations}}\\
Geometry-Only & 344.40 & $-0.72$ & $+0.09$ & $-0.18$ & $-0.16$ & 492 & ---\\
w/o Root Loss & 342.24 & $-3.48$ & $-5.78$ & $-2.17$ & $+0.28$ & 497 & ---\\
Head-Only & 327.75 & $-18.70$ & $-19.00$ & $-20.17$ & $+0.43$ & 494 & ---\\
Residual-Only & 315.48 & $-29.27$ & $-39.20$ & $-31.72$ & $+0.59$ & 496 & ---\\
\addlinespace[2pt]
\rowcolor{gray!10}\multicolumn{8}{l}{\textbf{C. Zero-Shot Controller Transfer (SONIC)}}\\
Raw & 408.78 & --- & --- & --- & --- & 493 & 0\\
\trackbackrow
\textbf{\methodname} & \textbf{393.18} & $\mathbf{-15.59}$ & $\mathbf{-18.71}$ & $\mathbf{-16.82}$ & $+0.68$ & 492 & \textbf{2.17}\\
\bottomrule
\end{tabularx}
\par\smallskip\parbox{\linewidth}{\footnotesize Paired TrackBack G-MPJPE differences (mm, 95\% CI) are $-55.95$ $[-66.35,-45.03]$ vs.\ GMR, $-16.02$ $[-22.40,-9.17]$ vs.\ TTO, and $-15.59$ $[-23.71,-6.74]$ vs.\ Raw on SONIC. On frames shared by Raw, TTO and TrackBack, the reductions over Raw are 12.25 and 28.27\,mm for TTO and TrackBack, respectively ($2.31\times$).}
\end{table*}

\begin{figure*}[t]
\centering
\includegraphics[width=\textwidth]{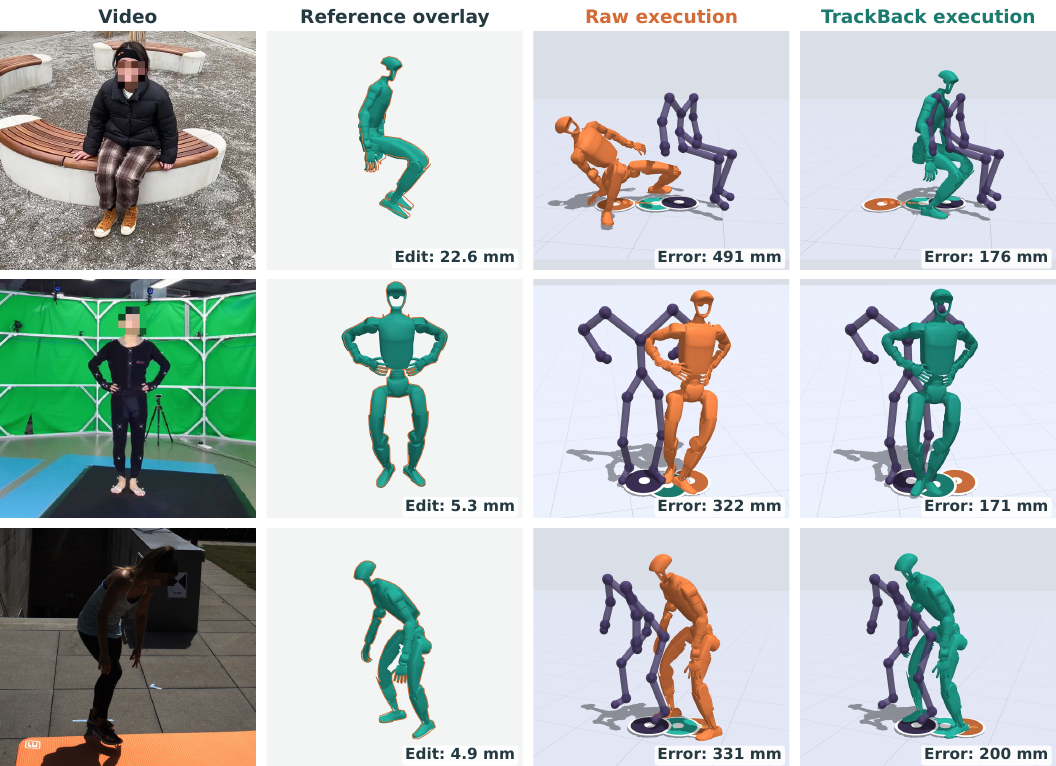}
\caption{\textbf{Qualitative execution on real video.} Rows show a bench sit on EMDB (where TrackBack sustains a balanced crouch without a simulated bench), a MotionPRO walk with lateral drift, and a side-balancing motion on RICH. From left to right: video frame, overlaid Raw and TrackBack references (with mean Procrustes-aligned edit), and MuJoCo executions against the human ground truth (purple), labeled with horizontal pelvis error to the human.}
\label{fig:gallery}
\end{figure*}

\noindent\textbf{Compared methods.} We organize evaluations into four clear groups: (1) \emph{External baselines}: \textbf{Raw} (pretrained base estimator) and \textbf{GMR}~\cite{araujo2025gmr} (geometric retargeting from the same video-decoded human pose); (2) \emph{Causal controls}: \textbf{Geometry-Only} (identical architecture, data, and training schedule as TrackBack, without execution gradients) and \textbf{w/o Root Loss} (removing explicit executed-root supervision $\mathcal{L}_{\mathrm{root}}$); (3) \emph{Interface variants}: \textbf{Head-Only}, \textbf{Residual-Only}, and our primary \textbf{TrackBack} (Sec.~\ref{sec:learning}); and (4) \emph{Training-free optimization}: \textbf{TTO} (Sec.~\ref{sec:opt_deploy}), isolating the benefits of amortizing execution feedback into learning.

\subsection{Main Results on Real-World Video}
\begin{figure*}[!t]
\centering\includegraphics[width=\textwidth]{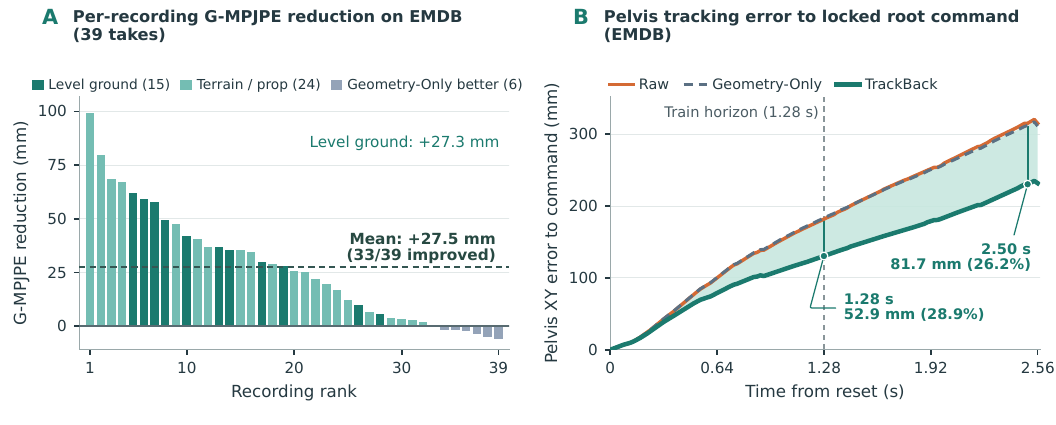}
\caption{\textbf{Execution gains across EMDB recordings and over time.} A: per-recording G-MPJPE reduction (Geometry-Only minus TrackBack), sorted across all 39 recordings. B: horizontal pelvis error to the locked root command (Root-Cmd) over the rollout, with shading and annotated reductions comparing TrackBack against Geometry-Only across and beyond the training horizon (vertical dashed line).}
\label{fig:emdb_analysis}
\end{figure*}

\noindent\textbf{Causal gain from execution supervision.} Table~\ref{tab:real_triplet} summarizes real-video execution accuracy in MuJoCo. On EMDB, \textbf{\methodname} substantially lowers world-frame execution error relative to \textbf{Raw} while slightly improving rollout completion at negligible reference pose cost. Critically, the identically trained \textbf{Geometry-Only} control yields virtually no world-frame gain, isolating closed-loop execution gradients\allowbreak---rather than added capacity or additional geometric fine-tuning---as the primary driver of improvement ($-27.5$~mm vs.\ Geometry-Only). As shown in Fig.~\ref{fig:emdb_analysis}A, this advantage holds uniformly across recordings ($33/39$ improved) rather than stemming from isolated outliers. Restricting evaluation to the strictly level-ground subset preserves the full gain, confirming that execution supervision improves core bipedal locomotion rather than exploiting terrain or prop artifacts.

\noindent\textbf{Cross-dataset generalization.} On the official \textbf{RICH} test split (Table~\ref{tab:real_triplet}), Raw and Geometry-Only yield nearly identical global errors, whereas TrackBack lowers G-MPJPE by $11.0$~mm over Geometry-Only---improving the majority of recordings ($39/50$) and camera views ($139/191$)---with a matched gain in $\text{W-MPJPE}_{100}$. These improvements hold across both low- and high-travel motions while raising rollout completions and slightly improving reference pose fidelity (Supp.\ Sec.~\ref{sec:supp_cohorts}). Consistent with this behavior, supplementary evaluation on indoor flat-ground \textbf{MotionPRO} clips shows that TrackBack leaves near-stationary poses undisturbed while reliably reducing drift during dynamic locomotion (Supp.\ Table~\ref{tab:motionpro_aux}).

\subsection{Mechanism Analysis and Design Choices}\label{sec:mechanism_analysis}
\noindent\textbf{How does a locked root steer the world path?} A central finding of our study is that improving executed root trajectories does not require editing the root command at all: while Raw and TrackBack prescribe frame-for-frame identical root trajectories and initial joint poses, dynamics-aware joint edits alone pull the simulated pelvis substantially closer to both the locked command (Root-Cmd, $-41.6$~mm) and the human (Root-GT, $-30.8$~mm; Table~\ref{tab:emdb_mechanism}). Removing explicit executed-root supervision (\textbf{w/o Root Loss}) retains minor local pose gains but causes world-frame and pelvis tracking improvements to nearly vanish (Fig.~\ref{fig:mechanism}B), confirming that supervising executed root motion is essential for teaching joints to steer global trajectories.

Inspecting the learned edit distribution across EMDB (Fig.~\ref{fig:mechanism}C) reveals a clear biomechanical pattern: the generator concentrates its largest adjustments at the \textbf{ankles} and distal upper body while leaving the core \textbf{waist} largely untouched, modulating ground-reaction impulses and momentum without distorting torso posture. Notably, this steering arises from coordinated whole-body edits rather than an isolated joint or naive smoothing: on a per-recording diagnostic subset, reverting only ankle-roll axes to Raw removes only a small fraction of the gain, whereas a fixed \textbf{Low-Pass} filter slightly degrades execution relative to Raw (Supp.\ Sec.~\ref{sec:supp_cohorts}). Fig.~\ref{fig:mechanism}A illustrates this fixed-root steering directly on a level-ground walk, where joint edits visibly pull the drifting robot back onto both the commanded and human paths.

\noindent\textbf{Interface spectrum.} Table~\ref{tab:emdb_mechanism}B examines where execution gradients should enter the pipeline. Adapting only the pretrained joint decoder (\textbf{Head-Only}) already recovers a substantial portion of the execution gain with zero extra inference modules, confirming that the video estimator itself can internalize closed-loop tracking physics. Conversely, freezing the estimator and training only the lightweight temporal adapter (\textbf{Residual-Only}) achieves statistically comparable global error---offering a practical plug-and-play interface for black-box estimators or non-RGB inputs---yet leaves rollout completions unchanged at the Raw baseline. We adopt the joint \textbf{TrackBack} model as our primary architecture because it closes execution feedback directly into the pretrained estimator while pairing it with temporal context: it delivers the highest completion rate among learned variants, tight multi-seed repeatability (SD $0.15$~mm), and statistically tighter tracking of the locked root command than Residual-Only (Supp.\ Table~\ref{tab:interface_exact}).

\noindent\textbf{Test-time optimization vs.\ single-pass amortization and retargeting.} Table~\ref{tab:emdb_mechanism}A contrasts TrackBack against two-stage retargeting and training-free test-time optimization. On shared video inputs, TrackBack outperforms \textbf{GMR} by a wide margin ($-56.0$~mm G-MPJPE), underscoring the benefit of execution-aware estimation over purely kinematic retargeting. Comparing against \textbf{TTO}---which optimizes each clip individually through the exact same frozen policy and world model---reveals a deeper trade-off beyond speed. Because \textbf{TTO} requires no training and enforces strict edit gates that conservatively fall back to Raw when uncertain, it preserves reference pose tightly and achieves the highest rollout completion. However, lacking human ground truth at test time, per-instance optimization can only enforce self-consistent tracking against the noisy Raw reference and is prone to local minima through contact dynamics, recovering less than half the error reduction at tens of seconds per clip. By amortizing closed-loop feedback alongside large-scale human supervision during training, \textbf{TrackBack} learns a smooth, generalizable physics prior that achieves over $2.3\times$ larger error reduction (Table~\ref{tab:emdb_mechanism}) with only $2.17$~ms of refinement overhead---over four orders of magnitude faster.

\subsection{Cross-Domain Transfer and Visualization}
\noindent\textbf{Zero-shot transfer to an unseen controller.} Because \textbf{\methodname} exports standard joint-and-root motion files, we pass the exact same exported EMDB references without retraining into \textbf{SONIC}~\cite{luo2026sonic}---an independent tracking stack with a distinct policy architecture, PD gains, robot model, and physics rate. \textbf{\methodname} retains a clear global execution gain ($-15.6$~mm; Table~\ref{tab:emdb_mechanism}C) with comparable completions across both learned interfaces (Supp.\ Table~\ref{tab:interface_exact}). This result rules out overfitting to a single policy and confirms that TrackBack learns a physically plausible, executable reference motion space independent of any specific tracking policy.

\begin{table}[t]
\centering\small
\setlength{\tabcolsep}{1.9pt}
\renewcommand{\arraystretch}{1.12}
\caption{\textbf{Zero-shot transfer to non-RGB robot motions on LaFAN1 S5~\cite{harvey2020lafan1}.} G-MPBPE (mm) measures execution error against the fixed original G1 command across 2,232 official windows (13 recordings); Succ. counts completed windows. Extended analyses are in Supp.\ Table~\ref{tab:lafan_transfer}.}
\label{tab:lafan}
\begin{tabularx}{\linewidth}{@{}Xrrr@{}}
\toprule
Method & G-MPBPE $\downarrow$ & $\Delta$ vs.\ Raw & Succ. $\uparrow$\\
\midrule
Raw & 177.58 & --- & 1,942\\
TTO & 174.20 & $-3.38$ & 1,943\\
\textbf{Residual-Only} & \textbf{167.56} & $\mathbf{-10.03}$ & \textbf{1,944}\\
\trackbackrow
\methodname{} (Residual) & 167.86 & $-9.72$ & 1,940\\
\bottomrule
\end{tabularx}
\par\smallskip{\footnotesize G-MPBPE averages world-frame errors over 14 rigid bodies.\par}
\end{table}

\noindent\textbf{Zero-shot transfer to non-RGB robot motions.} To test applicability beyond video inputs, Table~\ref{tab:lafan} evaluates our frozen residual interfaces and \textbf{TTO} on GMR-retargeted trajectories from \textbf{LaFAN1} Subject~5 without RGB features or human ground truth. Without visual inputs, the temporal branch of TrackBack alone (\textbf{TrackBack (Residual)}) nearly matches the standalone \textbf{Residual-Only} adapter; without any fine-tuning, both consistently improve tracking across $12/13$ recordings and clearly outperform conservative \textbf{TTO} (Supp.\ Table~\ref{tab:lafan_transfer}).

\noindent\textbf{Qualitative execution on real video.} Figure~\ref{fig:gallery} visualizes real-video rollouts across EMDB, MotionPRO, and RICH under identical root commands. On the challenging EMDB sitting clip---where the simulator lacks the physical bench---\textbf{Raw} collapses backward and triggers early termination, whereas \textbf{\methodname} dynamically sustains a balanced crouch and completes the full window. On MotionPRO and RICH, subtle joint adjustments likewise suppress lateral drift and tighten foot placement during dynamic side-balancing without visibly distorting posture.

\noindent\textbf{Temporal evolution and continuous rollouts.} Figure~\ref{fig:emdb_analysis}B tracks horizontal pelvis error against the locked root command (Root-Cmd) across the EMDB evaluation window. While Raw and Geometry-Only diverge almost identically from the command, TrackBack opens a clean, steadily widening separation---cutting tracking error by nearly $29\%$ at the $1.28$~s training horizon and sustaining a $26\%$ reduction through the end of the window. Importantly, these gains persist beyond single-window resets: on continuous $10$~s EMDB rollouts without intermediate resets, TrackBack lowers $\text{W-MPJPE}_{100}$ by $16.3$~mm, reduces window-aligned SE(3) error ($\text{WA-MPJPE}_{100}$) by $11.1$~mm, cuts relative trajectory error (RTE) from $8.9\%$ to $7.2\%$, and raises full-clip completions (Supp.\ Table~\ref{tab:window_sensitivity}; extended $30$~s LaFAN1 analyses in Supp.\ Table~\ref{tab:lafan_transfer}).

\section{Conclusion and Limitations}
We presented \textbf{TrackBack}, a lightweight, plug-in refinement module for improving humanoid motion executability via closed-loop execution feedback from a differentiable world model. By holding the estimated root trajectory strictly fixed and supervising both reference and predicted execution against morphology-aligned human ground truth, TrackBack demonstrates that subtle, dynamics-aware joint refinements alone can markedly improve executed root tracking and world-frame accuracy in MuJoCo. Across real-world videos, non-RGB robot motions, and zero-shot transfer to an unseen controller, our framework isolates closed-loop execution supervision as the primary driver of physical fidelity and delivers substantial accuracy and efficiency gains over both geometric baselines and test-time optimization.

\noindent\textbf{Limitations and future work.} While \textbf{TrackBack} delivers substantial gains across multi-second motions and sustains significant local world-tracking and trajectory improvements over $10$~s continuous EMDB rollouts, local benefits gradually taper toward neutral in the $20$--$30$~s tail of extended open-loop replays without odometry, where uncompensated heading errors continue to accumulate (Supp.\ Fig.~\ref{fig:supp_edit_rank} and Table~\ref{tab:lafan_transfer}). We attribute this boundary to the limited predictive horizon of current learned world models and the absence of closed-loop global state estimation rather than a limitation of execution-feedback learning itself; as longer-horizon world models, differentiable simulators, and closed-loop state estimators mature, our framework can naturally extend to sustained long-horizon execution. In addition, our current experiments focus on a single humanoid embodiment (Unitree G1) over flat simulated terrain without explicit obstacle or stair geometry, and our physical validation spans two distinct control stacks in MuJoCo simulation rather than comprehensive quantitative trials on physical hardware. Extending TrackBack to diverse humanoid morphologies, terrain-aware tracking, causal streaming inference, and systematic quantitative real-robot evaluation remains a key priority for future work.

\clearpage
{\fontsize{9pt}{10.2pt}\selectfont
\bibliographystyle{ieeenat_fullname}
\bibliography{main}
}
\clearpage
\twocolumn[{\centering\Large\textbf{\papertitle{\\}}\enspace---\enspace Supplementary Material\par\vspace{1em}}]
\appendix
\makeatletter
\renewcommand{\paragraph}{\@startsection{paragraph}{4}{\z@}%
  {1.8ex plus .4ex minus .2ex}{-1em}{\normalfont\normalsize\bfseries}}
\makeatother
\setcounter{figure}{0}
\renewcommand{\thefigure}{S\arabic{figure}}
\renewcommand*{\theHfigure}{supp.\arabic{figure}}
\setcounter{table}{0}
\renewcommand{\thetable}{S\arabic{table}}
\renewcommand*{\theHtable}{supp.\arabic{table}}
\section{Coordinates, Targets, and Metrics}
\label{sec:supp_metrics}

\paragraph{Morphology before spatial alignment.}
Human proportions are mapped to robot proportions along shared skeleton edges using \cref{eq:morph}.
We reconstruct the torso proxy from the pelvis and the midpoint of the two shoulders. The map, semantic correspondences, coordinate conversion, and torso proxy are fixed across raw, corrected, and executed motion. Because morphology alignment performs non-uniform segment scaling, it is applied prior to---and is not subsumed by---per-frame Procrustes alignment (PA).

\paragraph{Reference, prediction, and execution.}
Reference metrics use robot FK of $(q^\theta,p^0,R^0)$. WM metrics use predicted next states; native metrics use actual rigid-body simulator states and saved post-transition \texttt{ref\_frame} indices. Each state is matched to its actual target time, including any final-frame repeat. We score execution against three targets separately: human GT, the fixed Raw command and each method's own command.

\paragraph{Pose and world metrics.}
Root-local pose error (MPJPE-L) compares non-root landmarks after removing each motion's own root translation and full rotation (17 landmarks for video, 13 for non-RGB commands). Procrustes-aligned reference pose error (PA-Ref) fits a separate Sim(3) transform to the 18 reference and human landmarks in each video frame. G-MPJPE uses one translation and yaw registration of the human target to the initial Raw frame, shared across methods. W-MPJPE$_{100}$ aligns root translation and yaw at the first scored frame of each complete 100-step window. WA-MPJPE$_{100}$ fits a single fixed-scale SE(3) transform to all landmarks across the window. Both metrics score the continuous trajectory without resetting the simulator. Body-frame root velocity error ($E_{\mathrm{vel}}$, in m/s) compares the two root linear velocities in their respective body frames. Relative trajectory error (RTE) divides the mean root distance after one SE(3) fit over the shared prefix by the target path length. Success rate (SR) is the percentage of planned clips completed. Mean completion progress (Progress) averages the percentage of planned steps reached over all clips, including failures.

\section{Objective and Bounded Edits}
\label{sec:supp_objective}

\paragraph{Semantic fidelity.}
Both reference and predicted execution are compared with the same mapped human target in their own root-local frames. The semantic loss is
\begin{equation}
\begin{aligned}
    \ell_{\mathrm{sem}}(X,Y)={}&\ell_{\mathrm{pos}}(X,Y)+0.25\ell_{\mathrm{rot}}(X,Y)\\
      &+0.1\ell_{\mathrm{vel}}(X,Y)+0.025\ell_{\mathrm{acc}}(X,Y).
\end{aligned}
    \label{eq:semantic}
\end{equation}
These terms compare position, local semantic-frame orientation, velocity, and acceleration using robust normalized penalties. Let $L_{\mathrm{leg}}$ be mean left/right hip--knee--ankle length in the neutral robot. Position, velocity, and acceleration scales are $0.05L_{\mathrm{leg}}$, $0.5L_{\mathrm{leg}}$/s, and $5L_{\mathrm{leg}}$/s$^2$; the orientation scale is $10^\circ$. Frames are constructed from semantic skeleton edges, with an axis fallback for degeneracy. Valid masks exclude padding and the root from root-local position loss; temporal terms require valid two- or three-frame stencils. Per-frame PA is not used to move the training target.

\paragraph{Fixed-reference tracking.}
The policy follows $r^\theta$, but its tracking reward is scored against $r^0$. With composite reward $\rho_t$, maximum normalization $\rho_{\max}$, and predicted termination probability $\hat{\gamma}_t$,
\begin{equation}
    \mathcal{L}_{\mathrm{track}}
    =1-\operatorname{mean}_t(\rho_t/\rho_{\max})
      +2\operatorname{mean}_t(\hat{\gamma}_t).
\end{equation}
Explicit root losses compare predicted execution with the fixed original root in XY position, height, yaw, and velocity, using robust penalties normalized by $0.10$\,m, $0.05$\,m, $0.30$\,rad, and $0.50$\,m/s, respectively. The \emph{w/o Root Loss} control removes these four terms; root information inside the composite tracking reward remains.

\begin{table}[t]
\centering
\small
\caption{\textbf{Training loss coefficients.} Root terms form $\mathcal{L}_{\mathrm{root}}$; regularizers form $\mathcal{L}_{\mathrm{reg}}$.}
\label{tab:loss_weights}

\begin{tabular}{lr}
\toprule
Term & Weight \\
\midrule
Reference semantic GT & 0.5 \\
Execution semantic GT & 0.2 \\
Fixed-raw tracking & 1.0 \\
Root XY / Z / yaw / velocity & 0.35 / 0.025 / 0.025 / 0.05 \\
Joint acceleration & 0.001 \\
Excess joint acceleration & 0.01 \\
Joint-limit violation & 0.1 \\
Joint-edit prior & 0.0025 \\
\bottomrule
\end{tabular}
\end{table}

\paragraph{Identity-preserving output map.}
For each joint, $b=10^\circ$ and $u_{t,j}=\tanh z_{t,j}$. Available positive/negative margins are $b^+_{t,j}=\operatorname{clip}(q_j^{\max}-q_{t,j}^0,0,b)$ and $b^-_{t,j}=\operatorname{clip}(q_{t,j}^0-q_j^{\min},0,b)$. The edit is
\begin{equation}
    \delta q_{t,j}=
    \tfrac12(b^+_{t,j}+b^-_{t,j})u_{t,j}
    +\tfrac12(b^+_{t,j}-b^-_{t,j})|u_{t,j}|.
    \label{eq:safe}
\end{equation}
This is exactly zero for zero logits, bounds each edit, and does not increase existing joint-limit violations. Residual-Only predicts $z$ directly; partial estimator tuning uses its control-rate resampled output difference divided by $b$. TrackBack adds that normalized head difference to the CNN logits, evaluated on the head-adapted motion, and applies this map only once relative to the original reference. The map preserves the initial joint pose and sets padded edits to zero.

Acceleration regularization uses a robust penalty normalized by five times each joint's angle range. Excess acceleration penalizes RMS acceleration above 1.5 times raw, with a lower budget floor of 1\,rad/s$^2$. Limit violation and edit magnitude use $3^\circ$ and $5^\circ$ scales.

\paragraph{Termination and full-budget losses.}
Native-style height and gravity thresholds produce absorbing terminal states. Reward after termination is zero, with predicted termination probability set to one for remaining planned steps. Execution-GT and root terms assign normalized cost 10 to missing planned steps. Hard failure masks are not differentiated; finite active transitions and the learned termination probability retain gradients. All scheduled windows---including terminated ones---contribute full-budget terms to the batch loss.

\section{Training and Implementation}
\label{sec:supp_training}

\paragraph{Frozen and trainable components.}
The pretrained base estimator~\cite{xiong2026beyondretarget} extends a GVHMR video backbone~\cite{shen2024gvhmr} with a robot joint decoder. TrackBack jointly trains the joint-output head's adapter, output normalization, and output modules (214,237 parameters), together with the temporal CNN (242,569), totaling 456,806 parameters. The human-motion encoder and visual/temporal features, camera/root/contact branches, policy, and world model remain frozen. Residual-Only freezes every base module. Other variants tune the head alone (Head-Only), encoder plus head (1,332,697), or encoder plus head and CNN (1,575,266). Source-rate head differences are resampled to 50\,Hz after the nonlinear modules, rather than interpolating features before the head.

The CNN canonicalizes motion using initial root yaw and horizontal origin. Inputs contain joint angles, root position, 6D root rotation, root velocity, and scaled joint velocity. An initial-frame embedding has 32 dimensions. Five width-three dilated convolutions with 128 hidden channels give a 63-frame receptive field; a zero-initialized layer predicts 29 outputs. The implementation uses future context and is offline.

\paragraph{Closed-loop timing.}
The policy uses ten observation-history frames and a ten-frame future-reference goal. Its 29 actions are normalized joint-setpoint commands. The 71-dimensional WM state contains root position (3), quaternion (4), joint position (29), root linear/angular velocity (3+3), and joint velocity (29). The original Native evaluator uses 5\,ms physics steps and decimation four: 200\,Hz physics and 50\,Hz policy updates.

In an early matched per-instance ablation, editing the root together with the joints triggered the root-height limit at step 137. Keeping the root locked allowed the same controller to complete all 426 steps.

Each training example is a random valid crop of up to 128 frames at 50\,Hz, with SO(3) rotational interpolation. The raw-only initialization removes initial horizontal origin and applies the fixed ankle-height convention. Head/tail windows begin at frame zero and the latest valid start; each resets independently. Horizon is 16 initially, 32 from update 125, and 64 from update 500. For shorter clips, rollouts respect the available length; goals that extend beyond the clip use the final reference frame. No gradient graph spans two reset windows.

\paragraph{Training schedule.}
The primary comparisons use seed 42 and the final checkpoint at 20,340 updates, independently of internal validation scores. Training uses 30 sampled epochs of 678 updates each, effective batch 256, and 173,568 weighted draws per epoch. The sampled source weights for AMASS/BEDLAM/Human3.6M are $0.15$, $0.65$ and $0.20$, respectively. AdamW learning rates are $2.3\times10^{-4}$ for CNN, $3 \times 10^{-5}$ for the joint head, and $10^{-5}$ for the human-motion encoder, with weight decay $10^{-4}$ and gradient clipping at 1. A separate 5\% learning-rate warmup precedes cosine decay. WM losses begin after 25 GT-only updates and ramp over 100 updates. FP32 is used with TF32 and compilation disabled. These epochs are draw budgets, not exhaustive passes over unique entries. Training TrackBack runs on a single NVIDIA RTX 3090 in 10.7 hours (3.90 GB peak allocated / 4.88 GB reserved PyTorch memory).

Across three training seeds, the EMDB G-MPJPE difference for TrackBack relative to Raw was \mbox{$-28.20 \pm 0.15$~mm} (mean and sample SD).

\section{Test-Time Optimization (TTO)}
\label{sec:supp_optimization}

\paragraph{Objective and variables.}
Per-instance refinement learns no shared correction mapping. For each input, zero-initialized coordinates $\zeta$ define a piecewise-linear temporal joint residual with control points every four frames. A $\tanh$ map bounds joint edits by $10^\circ$; root motion, scale, and the initial joint pose are fixed. In contrast to the learned generator's joint-margin map, joint-limit violations are handled by a penalty and candidate eligibility checks. The objective is
\begin{equation}
\begin{aligned}
    \mathcal{L}_{\mathrm{inst}}(\zeta)={}&\mathcal{L}_{\mathrm{track}}\bigl(\hat{s}(\zeta),r^0\bigr)\\
       &+\lambda_{\mathrm{keep}}\mathcal{L}_{\mathrm{keep}}\bigl(r(\zeta),r^0\bigr)
       +\lambda_{\mathrm{rough}}\mathcal{L}_{\mathrm{rough}}(\zeta).
\end{aligned}
\label{eq:instance}
\end{equation}
Here $r(\zeta)$ is the corrected reference, $\lambda_{\mathrm{keep}}=0.1$, and $\lambda_{\mathrm{rough}}=0.005$. Fixed-raw preservation combines local body/joint discrepancy, per-frame PA edit, and joint-limit penalties. Roughness penalizes temporal residual derivatives and changes in final joint acceleration. Root/scale preservation terms are constant under this joint-only parameterization. Neither the objective nor candidate selection uses test human GT. These priors differ from the training-GT semantic objectives of \cref{eq:loss}.

\paragraph{Optimization and selection.}
TTO uses 32 Adam updates with learning rate 0.03 and gradient clipping at 1. The frozen policy/world model is unrolled in two independently reset H64 windows. Short motions retain $H=\min(64,T-1)$ and unique valid start indices, without padding the execution budget. At each update budget, the returned candidate minimizes WM-to-fixed-raw tracking loss among eligible iterates, including the unmodified initial reference. Eligibility requires raw-relative PA edit at most 6\,mm, mean joint edit at most $5^\circ$, joint-acceleration RMS at most three times raw, and no additional joint-limit violation within numerical tolerance. Simulator outcomes are used only for evaluation.

\paragraph{TTO on EMDB.} Of the 541 inputs, 391 yield a nonzero edit and 150 retain their original command, including three numerical fallbacks. Identical commands reuse the same execution. At this operating point, PA-Ref rises by 0.19\,mm and executed G-MPJPE falls by 13.08\,mm (95\% CI for the reduction $[8.52,17.08]$). TTO completes 504/541 planned windows, compared with 496 for Raw.

\paragraph{Correction latency.} We benchmark single 128-frame references on an RTX 3090 in synchronized FP32. Shared video estimation and downstream control are outside the timed region. We report the mean of the three per-input median wall times for each correction procedure. TrackBack includes head recomputation, resampling, temporal correction and joint bounding. TTO includes the iterative policy and dynamics passes and candidate selection.

\section{Evaluating recorded human motion}
\label{sec:supp_external}
All methods use the same image evidence and share a single registration of the human target to the initial Raw frame. On EMDB, all methods use the released person boxes, DPVO camera rotations, and the default focal length set to the image diagonal in pixels. The test simulator receives the reference at 50\,Hz. Its post-transition state is paired with the target index returned by the controller. A height or tilt termination is recorded separately from reaching the time budget. We compare each metric on the same valid frames and annotations for every method.

The EMDB evaluation contains 541 non-overlapping video contexts in 39 recordings from ten subjects. A context spans up to 120 source frames and supplies a centered execution of up to 128 control frames. Two blocks lack valid world registration. Of the 205 assigned level-ground blocks, 204 have valid world targets; completion counts include all 205. Reference pose and completion retain those blocks. G-MPJPE is averaged over target-valid frames within a block, blocks within a recording, then recordings equally. Uncertainty intervals resample subjects together with their recordings. Per-method Raw comparisons use the frames reached by the pair. The primary attribution comparison intersects the observed frames of Raw, Geometry-Only and TrackBack before scoring each method.

\paragraph{Controller transfer.} We pass the exported joint and root files directly to SONIC. Its official robot description, control gains and policy are held fixed within the Raw/TrackBack pair. The control frequency is 50\,Hz on both stacks. SONIC uses a 500\,Hz physics step and the training controller uses 200\,Hz. The world-frame score uses the same semantic landmarks and morphology-aligned targets. SONIC completes 493/541 Raw and 492/541 TrackBack reference windows.

\paragraph{EMDB matched comparisons.} The primary three-method comparison uses 539 world-valid blocks. TrackBack lowers G-MPJPE relative to Raw by $28.27$\,mm (95\% CI for the reduction $[20.89,34.90]$), improving 34/39 recordings. Relative to Geometry-Only, the median per-recording reduction is $25.87$\,mm. On EMDB frames shared with GMR, TrackBack wins 420/539 blocks and lowers pelvis-to-human error by $64.03$\,mm.

\section{Video datasets and additional metrics}
\label{sec:supp_cohorts}

\paragraph{Continuous replays.}
For the 39 EMDB recordings in Table~\ref{tab:window_sensitivity}, we select one 10\,s clip per recording using its identifier and length, retaining the previously fixed hash-based starts. The tracker follows a single reference from reset until the end of the clip or the first fall. Table~\ref{tab:real_triplet} resets the tracker separately for each short block.

\begin{table}[!t]\centering\footnotesize
\caption{\textbf{EMDB 10\,s continuous-horizon evaluation.} Errors use the common pre-failure prefix against the registered human, with equal weight per recording. Both 100-step metrics have complete windows in 36/39 recordings. RTE requires at least 5\,cm of target travel (38/39). Paired 95\% intervals resample subjects.}
\label{tab:window_sensitivity}
\setlength{\tabcolsep}{1.2pt}
\begin{tabular*}{\linewidth}{@{\extracolsep{\fill}}lrrr@{}}
\toprule
Metric & Raw & TrackBack & $\Delta$ vs.\ Raw [95\% CI]\\
\midrule
W-MPJPE$_{100}$ & 256.61 & 240.30 & $-16.31\,[-22.91,-10.26]$\\
WA-MPJPE$_{100}$ & 134.20 & 123.10 & $-11.10\,[-14.75,-6.92]$\\
MPJPE-L & 85.52 & 84.49 & $-1.03\,[-3.08,+1.01]$\\
$E_{\mathrm{vel}}$ & 0.438 & 0.423 & $-0.016\,[-0.022,-0.009]$\\
RTE & 8.91 & 7.18 & $-1.72\,[-3.34,-0.63]$\\
G-MPJPE & 859.60 & 836.97 & $-22.63\,[-79.92,+31.15]$\\
\midrule
SR & 58.97 & 64.10 & $+5.13\,[0.00,+14.29]$\\
Progress & 79.46 & 83.83 & $+4.37\,[-0.09,+9.09]$\\
\bottomrule
\end{tabular*}
\par\smallskip\parbox{\linewidth}{\footnotesize Distances are in mm and $E_{\mathrm{vel}}$ in m/s. WA-MPJPE$_{100}$ uses a fixed-scale SE(3) fit. RTE, SR and Progress are percentages, with differences in percentage points. Raw and TrackBack complete 500 distinct steps on 23/39 and 25/39 recordings. Requiring the repeated 501st step gives 23/39 and 24/39.}
\end{table}

\begin{table*}[!t]\centering\footnotesize
\caption{\textbf{Indoor flat-ground MotionPRO-28 and additional scene sensitivity.} Panel A scores all three methods against the same human targets over the first 125 control steps and the full shared pre-failure prefix. W-MPJPE$_{100}$ and WA-MPJPE$_{100}$ use complete 100-step windows, with a fixed-scale SE(3) fit for the latter. Of the 28 clips, nine exceed 2\,m of travel and 19 cover at most 2\,m. Panel B reports shared-prefix G-MPJPE on EMDB terrain/prop recordings and the separate synthetic BEDLAM2 set. All distances are in mm.}
\label{tab:motionpro_aux}
\setlength{\tabcolsep}{1.6pt}
\begin{tabular*}{\linewidth}{@{\extracolsep{\fill}}llrrrrrrrr@{}}
\toprule
\multicolumn{2}{l}{\textbf{A. MotionPRO}} & \multicolumn{4}{c}{First 125 steps} & \multicolumn{4}{c}{Full observed prefix}\\
\cmidrule(lr){3-6}\cmidrule(l){7-10}
Travel & Method & G-MPJPE & W-MPJPE$_{100}$ & WA-MPJPE$_{100}$ & MPJPE-L & G-MPJPE & W-MPJPE$_{100}$ & WA-MPJPE$_{100}$ & MPJPE-L\\
\midrule
All & Raw & 140.27 & 129.29 & 74.66 & 81.69 & 238.54 & 117.60 & 78.67 & 82.83\\
 & Geometry-Only & 142.20 & 128.99 & 75.23 & 81.49 & 256.36 & 118.34 & 78.79 & 82.34\\
 & TrackBack & 137.86 & 126.82 & 73.50 & 80.42 & 243.13 & 115.75 & 77.49 & 81.20\\
\addlinespace[2pt]
$>2$\,m & Raw & 206.41 & 185.38 & 106.55 & 103.86 & 425.20 & 158.12 & 108.09 & 102.71\\
 & Geometry-Only & 209.20 & 182.92 & 107.40 & 104.22 & 472.57 & 160.88 & 108.89 & 102.35\\
 & TrackBack & 196.70 & 177.39 & 103.29 & 101.98 & 435.05 & 154.23 & 106.42 & 100.70\\
\addlinespace[2pt]
$\leq2$\,m & Raw & 108.94 & 102.72 & 59.55 & 71.18 & 150.12 & 98.41 & 64.74 & 73.42\\
 & Geometry-Only & 110.46 & 103.44 & 59.99 & 70.72 & 153.95 & 98.20 & 64.53 & 72.86\\
 & TrackBack & 109.99 & 102.87 & 59.39 & 70.21 & 152.23 & 97.53 & 63.79 & 71.96\\
\bottomrule
\end{tabular*}
\par\smallskip
\begin{tabular*}{\linewidth}{@{\extracolsep{\fill}}lrrrrr@{}}\toprule
\textbf{B. Additional scene controls} & Blocks & Raw & Geometry-Only & TrackBack & TrackBack $-$ Raw [95\% CI]\\
\midrule
EMDB, terrain or prop interaction & 335 & 377.77 & 376.65 & 348.95 & $-28.83\,[-35.83,-19.24]$\\
BEDLAM2, synthetic & 24 & 350.04 & 364.05 & 298.43 & $-51.61\,[-132.24,+12.49]$\\
\bottomrule\end{tabular*}
\par\smallskip\parbox{\linewidth}{\footnotesize On MotionPRO, TrackBack improves first-125-step G-MPJPE over Geometry-Only on 8/9 high-travel and 10/19 low-travel clips. Over complete prefixes, the paired differences are $-37.53$\,mm $[-73.69,-1.61]$ and $-1.72$\,mm $[-9.41,+3.95]$, respectively. Each method completes 25/28 clips (6/9 high-travel, 19/19 low-travel).}
\end{table*}

\paragraph{Short-window frame conventions.}
Table~\ref{tab:real_triplet} includes the last recorded transition in G-MPJPE. Excluding failure transitions and repeated final targets leaves 538 EMDB blocks. Raw, Geometry-Only and TrackBack then score 341.53, 340.82 and 313.49\,mm overall, and 291.08, 291.01 and 263.84\,mm on the 204 level-ground blocks. EMDB W-MPJPE$_{100}$ uses this strict convention throughout, with complete windows in 480 blocks overall and 193 on level ground.

On the official RICH test split, the same exclusions reduce the common steps from 104,070 to 103,086 and complete 100-step windows from 733 to 732. Strict G-MPJPE is 245.11, 245.13 and 234.21\,mm for Raw, Geometry-Only and TrackBack, respectively. Strict W-MPJPE$_{100}$ is 228.78, 229.17 and 217.95\,mm. The paired TrackBack minus Geometry-Only differences are $-10.93$\,mm $[-18.76,-3.72]$ and $-11.22$\,mm $[-18.97,-3.87]$, respectively. For target travel up to 1\,m (816 blocks) and above 1\,m (168 blocks), the corresponding G-MPJPE differences are $-10.83$ and $-11.93$\,mm under the main convention, and $-10.75$ and $-11.90$\,mm under strict scoring. Blocks are averaged within recordings, with equal weight per recording and intervals clustered by subject.

\paragraph{Qualitative video and indoor transfer.}
The official RICH test feature package contains no raw RGB video. The bottom row of Fig.~\ref{fig:gallery} therefore shows a calibrated outdoor RICH validation clip with RGB frames (P13, frame~80, 2.50\,s after reset). The upper rows show EMDB P9\_76 (frame~1243, 0.74\,s) and MotionPRO FJH (frame~6850, 2.40\,s). MotionPRO uses one prespecified centered cam1 clip per folder and common nominal intrinsics. Travel is the cumulative horizontal human path length over the full clip, including returns. All 28 folders count toward completion. Table~\ref{tab:motionpro_aux} reports matched temporal supports and the remaining scene controls.

\begin{table}[!tbp]\centering
\caption{\textbf{Execution on frames common to Raw, Residual-Only and TrackBack.} Errors and paired TrackBack minus Residual-Only differences in mm. Root-Cmd and Root-GT denote horizontal pelvis error to the command and the registered person. Intervals use 10,000 paired bootstrap draws, clustered by subject on EMDB (recordings equally weighted), and by take on high-travel MotionPRO (nine).}\label{tab:interface_exact}
\footnotesize\setlength{\tabcolsep}{2.6pt}
\resizebox{\linewidth}{!}{%
\begin{tabular}{@{}lrrr@{\hspace{7pt}}r@{}}
\toprule
Metric & Raw & {\scriptsize Residual-Only} & {\scriptsize TrackBack} & $\Delta$ [95\% CI]\\
\midrule
\multicolumn{5}{l}{\emph{EMDB, training controller}}\\
G-MPJPE & 344.57 & 315.30 & 316.58 & $+1.28$ [$-0.45,+2.78$]\\
Root-Cmd & 157.62 & 118.44 & 116.26 & $-2.18$ [$-3.71,-0.60$]\\
Root-GT & 279.11 & 247.38 & 248.67 & $+1.30$ [$-0.79,+2.97$]\\
\midrule
\multicolumn{5}{l}{\emph{EMDB, zero-shot SONIC}}\\
G-MPJPE & 407.72 & 391.28 & 391.49 & $+0.21$ [$-2.68,+3.70$]\\
Root-Cmd & 251.92 & 233.39 & 232.56 & $-0.84$ [$-4.43,+3.26$]\\
Root-GT & 355.67 & 338.65 & 338.20 & $-0.45$ [$-3.71,+3.60$]\\
\midrule
\multicolumn{5}{l}{MotionPRO, G-MPJPE over the first 2.50\,s}\\
Travel $>2$\,m & 206.41 & 200.16 & 196.70 & $-3.46$ [$-10.02,+3.23$]\\
\bottomrule
\end{tabular}}
\end{table}

\begin{table*}[!t]\centering\small
\renewcommand{\arraystretch}{1.12}
\setlength{\tabcolsep}{6pt}
\caption{\textbf{Non-RGB tracking of fixed G1 commands on LaFAN1 Subject~5.} Panel A resets each short clip. Both learned adapters improve G-MPBPE in 12 of 13 recordings. At 50 matched starts, Residual-Only lowers G-MPBPE by 11.05\,mm with a reset and by 10.95\,mm over the same first 2.12\,s of continuous replay. Panel B compares Raw / Residual-Only on shared pre-failure frames of 94 non-overlapping 30\,s segments per batch.}
\label{tab:lafan_transfer}
\begin{tabular*}{\linewidth}{@{\extracolsep{\fill}}lrrr@{}}
\toprule
\rowcolor{gray!10}\multicolumn{4}{l}{\textbf{A. Short windows} \quad 2,232 overlapping clips, reset every clip and tracked for 2.12\,s}\\
Method & G-MPBPE $\downarrow$ & $\Delta$ vs.\ Raw & Succ. $\uparrow$\\
\midrule
Raw & 177.58 & --- & 1,942\\
Residual-Only & \textbf{167.56} & $\mathbf{-10.03}$ & 1,944\\
\mbox{\methodname{} (Residual)} & 167.86 & $-9.72$ & 1,940\\
TTO & 174.20 & $-3.38$ & 1,943\\
\bottomrule
\end{tabular*}
\par\smallskip
\setlength{\tabcolsep}{2pt}
\begin{tabular*}{\linewidth}{@{\extracolsep{\fill}}llrrrrrr@{}}
\toprule
\multicolumn{8}{l}{\textbf{B. Three-stage continuous evaluation} \quad Raw / Residual-Only}\\
\midrule
Replay & Stage & $n/n_{\mathrm W}$ & W-MPJPE$_{100}$ & WA-MPJPE$_{100}$ & MPJPE-L & $E_{\mathrm{vel}}$ & G-MPBPE\\
\midrule
Main & 0--10 & 94/84 & 209.42/195.25 & 95.60/90.81 & 57.08/55.70 & 0.394/0.387 & 530.54/477.56\\
 & 10--20 & 71/68 & 204.58/210.60 & 99.59/98.93 & 59.15/58.42 & 0.336/0.335 & 1375.66/1328.93\\
 & 20--30 & 64/63 & 210.80/207.86 & 102.24/102.94 & 56.17/55.93 & 0.350/0.343 & 2105.76/2375.29\\
\addlinespace[2pt]
Repeat & 0--10 & 94/84 & 206.04/198.66 & 95.33/92.64 & 57.76/56.25 & 0.399/0.391 & 516.40/529.29\\
 & 10--20 & 69/67 & 201.97/201.77 & 98.26/97.18 & 58.69/57.96 & 0.337/0.331 & 1365.47/1397.50\\
 & 20--30 & 63/62 & 201.91/204.04 & 96.15/97.34 & 55.14/54.72 & 0.327/0.324 & 1973.43/2158.07\\
\bottomrule
\end{tabular*}
\par\smallskip\parbox{\linewidth}{\footnotesize Stages are in seconds, distances in mm, and $E_{\mathrm{vel}}$ in m/s. WA-MPJPE$_{100}$ uses a fixed-scale SE(3) fit. For each stage, $n$ counts segments with shared frames and $n_{\mathrm W}$ counts those with a complete 100-step window. G-MPBPE averages all valid frames in the period. Main-batch completions are 63/94 for both methods, with progress 76.3\%/76.2\%. In the repeat, completions are 63/94 and 65/94, with progress 76.7\%/76.2\%.}
\end{table*}

\paragraph{EMDB scene stratification.}
Before computing stratified scores, we reviewed all 39 recordings at 45-frame intervals, including both endpoints, and inspected ambiguous contacts at finer intervals. The 15 level-ground takes are 09, 27, 28, 33, 35, 37, 42, 44, 51, 55, 59, 65, 69, 79 and 80. The other 24 include stairs, curbs, slopes or load-bearing contact with props anywhere in the recording. Nearby unused objects were compatible with level ground. Omitting each level-ground take in turn gives TrackBack minus Geometry-Only G-MPJPE differences from \mbox{$-29.50$ to $-24.81$~mm}.

Table~\ref{tab:real_triplet} uses 10,000 paired subject-bootstrap draws on frames shared by all three methods. With 5,000 paired subject draws, the EMDB reductions relative to Raw are 41.56\,mm for Root-Cmd (95\% CI $[31.25,50.30]$) and 30.76\,mm for Root-GT ($[22.61,37.83]$). Both procedures use seed 3407.

\paragraph{Window length and drift.} Figure~\ref{fig:emdb_analysis}B uses 501 shared blocks at $1.28$\,s and 468 at $2.50$\,s. For Raw, Geometry-Only, and TrackBack, Root-Cmd errors are 181.85, 183.40, and 130.46\,mm at the first time point and 315.19, 312.09, and 230.35\,mm at the second.

\paragraph{Exact-frame comparison of the two learned interfaces.}
We intersect the executed transitions of Raw, Residual-Only and TrackBack before scoring each method, matching both the simulation step and the controller's reference index to the same valid human target. Both controllers use identical Raw states across archives. With the original tracker, the intersection retains 63,667 world-valid transitions from 539 blocks in 39 EMDB recordings (10 subjects); 14 blocks have paired runs that end at different steps. SONIC retains 61,964 such transitions. The 541-block completion counts for Raw/Residual-Only/TrackBack are 496/496/500 and 493/492/492, respectively. The high-travel MotionPRO subset uses the first 125 transitions. Every method reaches this point on every clip. The same Residual-Only checkpoint is used throughout.

\paragraph{Where the joint edits act.} Across 67,617 EMDB reference frames, ankle edits have mean and 95th percentile $3.68^\circ$ and $9.13^\circ$, upper-body edits $2.67^\circ$ and $6.86^\circ$, and waist edits $1.00^\circ$ and $2.83^\circ$. On a diagnostic subset with one clip per recording, replacing both edited ankle-roll commands with Raw raises G-MPJPE by $1.97$\,mm. A fixed five-tap binomial Low-Pass filter scores $0.41$\,mm worse than Raw and $40.32$\,mm worse than TrackBack on the same subset. In the three-method comparison, both pelvis errors improve over Raw on 334/539 blocks. Removing the explicit root loss retains $3.73$\,mm of root-local pose improvement.

\section{Tracking existing robot motions without RGB}
\label{sec:lafan_transfer}
We retarget the 13 recordings of LaFAN1's \href{https://github.com/ubisoft/ubisoft-laforge-animation-dataset/tree/94084601bacdf9cc3764b5c73daaeccae6035fac}{official Subject~5 split} to G1 with GMR. All methods track the original G1 command in MuJoCo. Residual-Only takes robot commands directly. \methodname{} (Residual) uses the jointly trained temporal adapter alone, since the estimator head requires video features.

\begin{figure}[!htb]
\centering
\includegraphics[width=\linewidth]{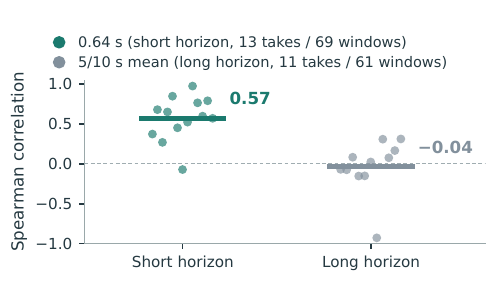}
\caption{\textbf{Local edit rankings on LaFAN1 Subject~5.} The eight probes add or subtract half the Residual-Only joint correction over the whole body, both legs, the support leg, or the swing leg. We compare the world model's $0.64$~s cost ranking with MuJoCo's ranking at $0.64$~s or by mean cost at $5$ and $10$~s. Each dot is one recording's mean Spearman correlation. Horizontal lines show the averages across 13 short-horizon or 11 long-horizon recordings.}
\label{fig:supp_edit_rank}
\end{figure}

\paragraph{Reset and continuous tracking.} The short windows follow the official 65-frame clips at 30\,Hz, spaced 40 frames apart. We resample at 50\,Hz and compare the 14 executed rigid-body positions with the original G1 command on frames reached by all four methods. Panel A of Table~\ref{tab:lafan_transfer} averages G-MPBPE within each window, then weights windows equally. Completion counts include all scheduled windows.

In Fig.~\ref{fig:supp_edit_rank}, each edit is a three-second pulse on the Raw command starting at 10\,s. Relative ankle height and speed in the reference give complementary weights for the support and swing legs. All probes share the same pre-edit trajectory, and the world model starts from the archived MuJoCo state and tracker history.

For Table~\ref{tab:lafan_transfer}B, Main and Repeat independently replay the same 94 segments with identical commands and initial states, changing only the GPU batch layout. Both batches reproduce the early and middle root-local pose gains, while the absolute paths diverge over longer contact sequences without odometry.

We score the continuous trajectories on the common pre-failure prefix and average segments within each recording. Paired 95\% intervals resample recordings, since all motions come from one subject. In the first 10\,s of the main batch, Residual-Only reduces W-MPJPE$_{100}$ by 14.17\,mm, WA-MPJPE$_{100}$ by 4.79\,mm, MPJPE-L by 1.39\,mm and body-frame velocity error by 0.007\,m/s. Their paired intervals all exclude zero. At 10--20\,s the root-local pose improvement persists in both batches ($-0.73$ and $-0.72$\,mm). At 20--30\,s the intervals for all four metrics include zero in both batches. Mean global body error increases in that period in both replays, with wide intervals. Accumulated heading error dominates long-range path drift in the absence of global state feedback.

\end{document}